\documentclass[10pt,twocolumn,letterpaper]{article}

\usepackage{wacv}              

\newcommand{\red}[1]{{\color{red}#1}}

\definecolor{wacvblue}{rgb}{0.21,0.49,0.74}
\usepackage[pagebackref,breaklinks,colorlinks,allcolors=wacvblue]{hyperref}
\usepackage{cuted}
\usepackage{caption}

\def\wacvPaperID{538} 
\def\confName{WACV}
\def\confYear{2027}

\title{GraLagGS: Physics-Aware Graph Lagrangian Dynamics \\for Predictive 3D Gaussian Splatting}

\author{Shogo Sato, Shoichiro Takeda, Takuhiro Kaneko, Tomoyasu Shimada, \\Riku Inoue, Kazuhiko Murasaki, Takashi Sano, Ryuichi Tanida\\
NTT, Inc.\\
{\tt\small shg.sato@ntt.com}
}

\begin{document}
\maketitle

\begin{abstract}
Dynamic 3D Gaussian Splatting (3DGS) enables high-quality reconstruction of time-varying scenes, but reliable extrapolation remains challenging.
As one promising approach, LagrangeGS improves extrapolation by modeling Lagrangian dynamics of Gaussian particles to ensure physical consistency.
However, the resulting dynamics may not strictly follow Lagrangian dynamics because it assumes independent-particle dynamics for computational tractability and applies post-hoc alignment to consider relationships between particles, leading to low-quality and physically-inconsistent extrapolation.
To follow Lagrangian dynamics, we propose GraLagGS that exploits a Lagrangian graph neural network (L-GNN) to model Lagrangian dynamics of Gaussian particles while naturally considering the particle relationships via its graph structure.
A naive approach exploiting a L-GNN is to assign each particle as a single node in a graph, but it is computational intractable due to the large number of particles ($\sim$$10^4$ particles). Therefore, GraLagGS constructs a lightweight graph with $\sim$$10^2$ control nodes through our graph initialization and topology optimization.
Consequently, GraLagGS enables to follow Lagrangian dynamics well and improves extrapolation with a practical computational tractability.
Experiments demonstrate that GraLagGS outperforms LagrangeGS in extrapolation across three benchmarks, while also supporting time reversal and counterfactual physics-based editing.
\end{abstract}

\begin{figure}
\centering
\includegraphics[width=0.95\linewidth]{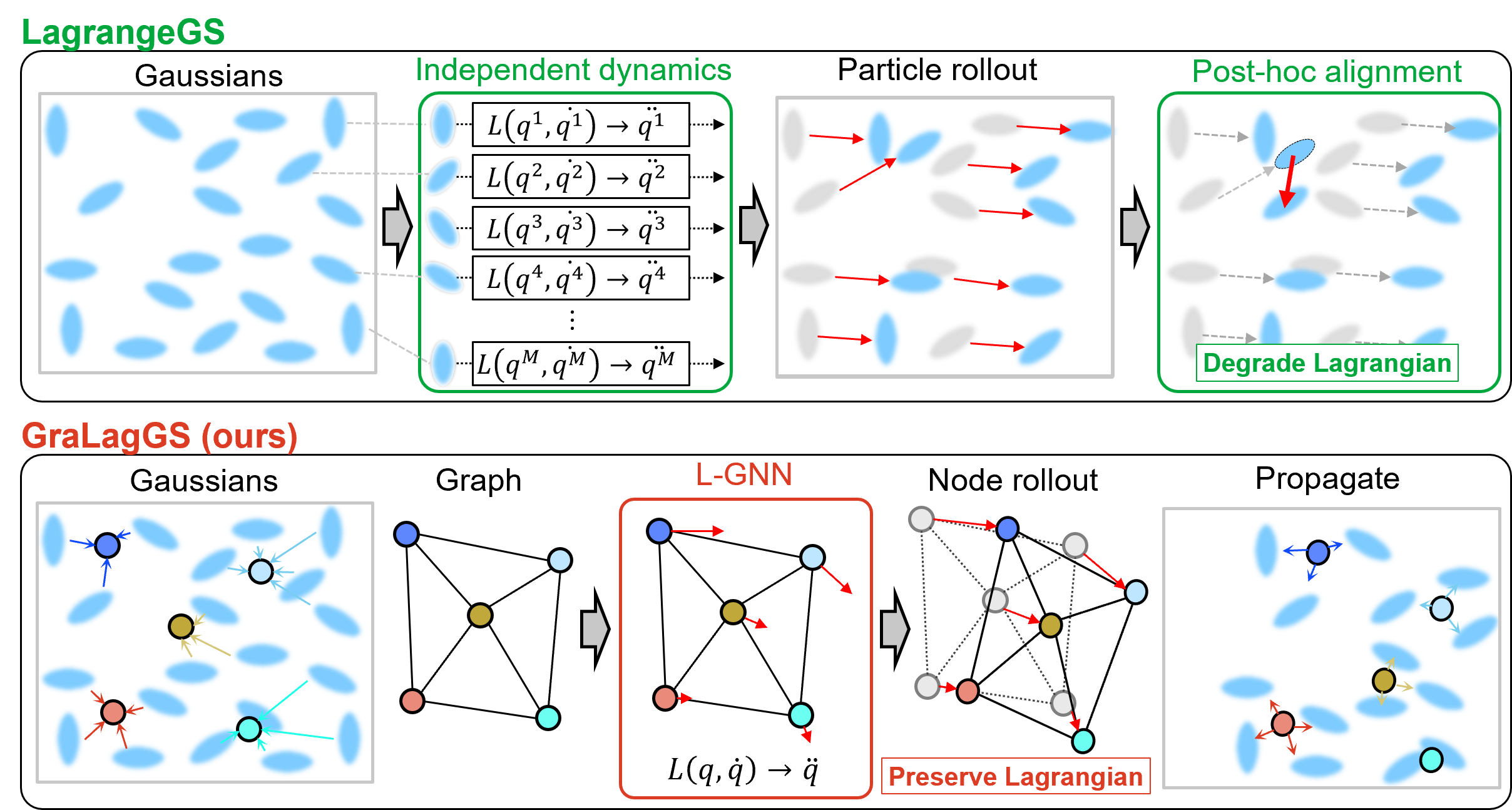}
\vspace{-4mm}
\caption{\label{fig1} \textbf{Conceptual comparison between LagrangeGS and GraLagGS.} LagrangeGS models dense Gaussian particles independently and subsequently applies post-hoc alignment, hence, the resulting dynamics may not strictly follow Lagrangian dynamics. In contrast, to follow Lagrangian dynamics well, GraLagGS employs a lightweight graph construction, and models Lagrangian dynamics with L-GNN. Finally, we propagate the node dynamics to the dense Gaussian particles.}
\vspace{-6mm}
\end{figure}

\vspace{-4mm}

\section{\label{sec1} Introduction}
Dynamic 3D Gaussian Splatting (3DGS)~\cite{kerbl20233d} enables high-quality reconstruction of time-varying scenes from multi-view videos~\cite{pumarola2021d, li2023dynibar, wu20244d, yang2024deformable}. Most existing methods fit the temporal deformation of dense Gaussian particles (or particles for short) to observed videos and achieve accurate reconstruction within the observed time range (interpolation). However, their motion representations are learned primarily from visual consistency and do not explicitly incorporate physical principles, resulting in low-quality reconstruction outside the observed time range (extrapolation). 
Recent approaches improve reconstruction quality during extrapolation by explicitly modeling particle velocity and acceleration~\cite{li2025freegave, li2025trace}; however, they do not explicitly define how these kinematic quantities evolve over time according to physical laws, leading to physically inconsistent motion and geometric degradation during extrapolation.

To improve the reconstruction quality, LagrangeGS~\cite{sato2026lagrangegs} explicitly models Lagrangian dynamics of particles with a Lagrangian neural network (LNN)~\cite{cranmer2020lagrangian, xiao2024generalized} that enforces physical consistency.
However, it assumes independent-particle dynamics for computational tractability and applies a post-hoc alignment to consider relationships between neighboring particles; consequently, the resulting dynamics may not strictly follow Lagrangian dynamics, often leading to low-quality and physically-inconsistent reconstruction during extrapolation.

In this paper, we propose GraLagGS, a graph-structured Lagrangian framework for dynamic 3DGS, that exploits a Lagrangian graph neural network (L-GNN)~\cite{cranmer2020lagrangian, xiao2024generalized, bhattoo2022learning} to model Lagrangian dynamics of particles while naturally considering the particle relationships via its graph structure as depicted in \cref{fig1}.
A naive approach constructing a graph is to assign each particle as a single node in the graph, but it causes computational intractability due to the large number of particles ($\sim$$10^4$ particles).
To solve this issue, GraLagGS represents the particle dynamics using a set of control nodes, each associated with multiple particles, and shrinks the naive graph through our lightweight graph construction. 
In this graph construction, we initialize the edges between control nodes using network-Voronoi partitioning~\cite{erwig2000graph} and further optimize the topology by partitioning separated objects and merging redundant nodes in highly rigid regions.
Consequently, GraLagGS constructs a lightweight graph with $\sim$$10^2$ nodes that retains more nodes in complex deformable regions while removing redundant ones in rigid regions.
With this lightweight graph, GraLagGS efficiently models Lagrangian dynamics of particles via the graph structure and achieves high-quality and physical-consistency reconstruction during extrapolation.

We evaluate GraLagGS on the Dynamic Object~\cite{li2023nvfi}, Dynamic Indoor Scene~\cite{li2023nvfi}, and NVIDIA Dynamic Scene~\cite{li2023nvfi} benchmarks, with extrapolation beyond the observed time range. 
GraLagGS outperforms LagrangeGS in the reconstruction quality during extrapolation across three dynamic-scene benchmarks, while also supporting time reversal and counterfactual physics-based editing.

Our contributions are summarized as follows:
\begin{itemize}
\item We propose GraLagGS, a graph-structured Lagrangian framework for 3DGS that exploits an L-GNN to model Lagrangian dynamics while naturally considering relationships between neighboring particles.
\item We introduce a novel graph initialization and topology optimization to construct a lightweight graph, enabling GraLagGS to follow Lagrangian dynamics well while preserve the computational tractability.
\item We demonstrate that GraLagGS consistently improves reconstruction quality over LagrangeGS across three dynamic-scene benchmarks while also supporting time reversal and counterfactual physics-based editing.
\end{itemize}

\begin{figure*}[t]
\centering
\includegraphics[width=0.9\textwidth]{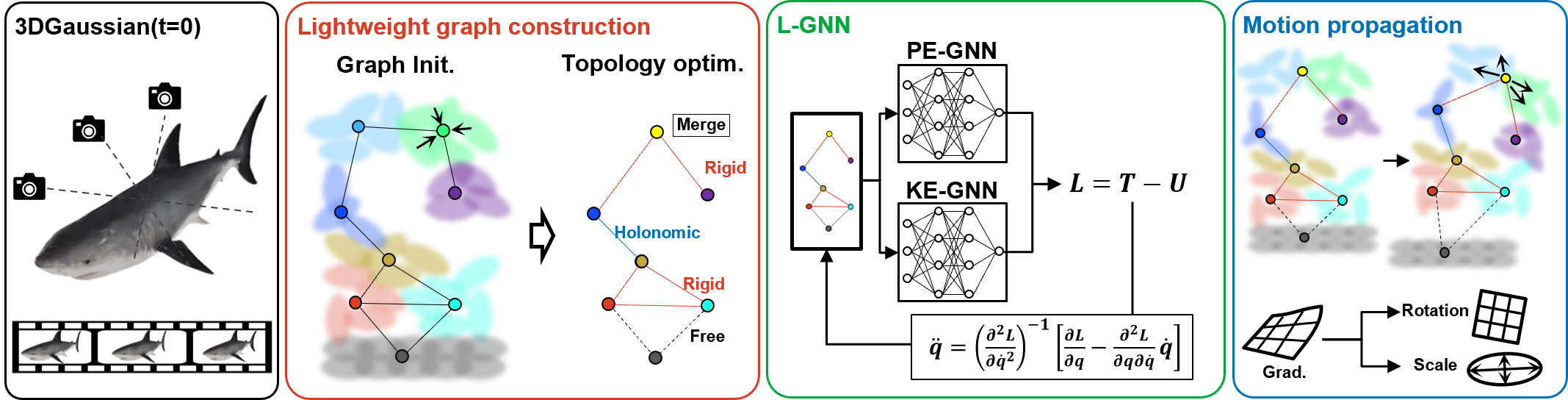}
\vspace{-3mm}
\caption{\label{fig2} \textbf{Overview of GraLagGS.} Multi-view videos are first reconstructed as dynamic 3D Gaussians. Subsequently, control nodes are sampled from the dense Gaussian particles to construct an lightweight graph by our graph initialization and topology optimization. The resulting graph is evolved with L-GNN. The control-node dynamics is propagated to the particles to update their positions, rotations, and scales, along with the polar decomposition.}
\vspace{-4mm}
\end{figure*}

\section{\label{sec2} Related Works}
\textbf{Dynamic 3D scene reconstruction.} Dynamic neural rendering was initially developed with time-conditioned Neural Radiance Fields (NeRFs)~\cite{mildenhall2021nerf}, using temporal embeddings or deformation fields to represent scene evolution~\cite{pumarola2021d, li2023dynibar}. Dynamic 3DGS methods subsequently represented time-varying scenes with explicit Gaussian particles whose positions, rotations, and scales evolve over time, enabling high-quality reconstruction with efficient rendering~\cite{wu20244d, yang2024deformable}. Most of these methods learn temporal deformation directly from observed videos and are therefore primarily designed for interpolation within the training range. SC-GS~\cite{huang2024sc} represents dynamic 3DGS using control nodes and propagates their deformation to particles, while DGT~\cite{zhang2024dynamics} constructs graph-based representations of node trajectories to capture structured motion. Although these approaches provide efficient representations of dynamic 3DGS, they do not explicitly model how physical states evolve according to physical laws, limiting their applicability to reliable extrapolation.\smallskip

\noindent\textbf{Physics-aware scene representations.} 
Physics-aware methods incorporate motion variables or physical priors to improve extrapolation quality. 
NVFi~\cite{li2023nvfi} jointly learns a scene representation and a 3D velocity field, while FreeGave~\cite{li2025freegave} and TRACE~\cite{li2025trace} explicitly model particle velocity and acceleration from multi-view observations.
These approaches improve extrapolation by representing such kinematic quantities, but predict them without modeling the governing physical dynamics. ParticleGS~\cite{quan2025particlegs} models dense Gaussian particles with latent physical states and learns their continuous-time evolution, whereas NeHaD~\cite{qin2025neural} constrains particle deformation using Hamiltonian mechanics. 
However, these approaches still impose physical priors on visually fitted deformation fields rather than explicitly modeling the underlying Lagrangian dynamics.
LagrangeGS~\cite{sato2026lagrangegs} explicitly models the Lagrangian dynamics of particles using an LNN governed by the Euler--Lagrange equations.
For computational tractability, however, it assumes independent-particle dynamics and applies post-hoc alignment to consider relationships between neighboring particles; consequently, the resulting dynamics may not strictly follow Lagrangian dynamics.
GraLagGS instead exploits an L-GNN for control nodes to model Lagrangian dynamics while naturally considering the particle relationships via its graph structure.
Another line of work represents dynamic 3DGS with explicit physical simulators such as Material Point Method (MPM)~\cite{sulsky1994particle, hu2019chainqueen}. These methods simulate scene deformation under specified material properties and external conditions~\cite{liu2024physics3d, xie2024physgaussian}. 
While such simulators provide strong physical priors, differentiable simulation can lead substantial computational costs. GraLagGS learns Lagrangian dynamics directly from observed trajectories without physical simulator.\smallskip 

\noindent\textbf{Lagrangian neural dynamics.} 
Neural ordinary differential equations~\cite{chen2018neural} provide a general framework for continuous-time dynamics but do not explicitly impose classical mechanical structure. 
Hamiltonian Neural Networks~\cite{greydanus2019hamiltonian} derive conservative dynamics through Hamilton's equations, while LNN~\cite{cranmer2020lagrangian} learn the Lagrangian and derive state evolution through the Euler--Lagrange equations. 
For interacting systems, L-GNN represent components as nodes and their interactions as edges, enabling coupled-dynamics modeling~\cite{bhattoo2022learning}. 
GraLagGS utilize L-GNNs for dynamic 3DGS through a lightweight graph construction including graph initialization and topology optimization.
\section{\label{sec3} Method}
\subsection{\label{sec:prelim} Preliminaries}
\noindent\textbf{3DGS.} 
3DGS~\cite{kerbl20233d} represents a scene as a set of explicit anisotropic 3D Gaussian particles.
Each particle has its 3D position, rotation, scale, opacity, and appearance, and is projected onto the image plane for differentiable splatting and alpha blending.
This explicit representation enables high-quality novel-view synthesis with efficient rendering.
We refer readers to Sec.~3-6 of \cite{kerbl20233d} for further details.\smallskip

\noindent\textbf{Lagrangian dynamics.} 
In what follows, we omit the explicit dependence on time $t$ for notational simplicity, unless otherwise specified.
Consider a system of $M$ particles in three-dimensional space, where $q_i \in \mathbb{R}^3$ denotes the generalized coordinate of the $i$-th particle.
We define the stacked coordinate $q$ and velocity vectors $\dot{q}$ as
\begin{align}
    q=\begin{pmatrix}
        q_1\\
        q_2\\
        \vdots\\
        q_M
    \end{pmatrix} \in \mathbb{R}^{3M},
    \quad
    \dot{q}=\begin{pmatrix}
        \dot{q}_1\\
        \dot{q}_2\\
        \vdots\\
        \dot{q}_M
    \end{pmatrix} \in \mathbb{R}^{3M}.
\end{align}
Then, the Lagrangian $L(q,\dot{q})$ is defined as
\begin{equation}
L(q,\dot{q}) = T(q,\dot{q}) - U(q),
\label{eq:euler_lagrange0}
\end{equation}
where $T(q,\dot{q})$ and $U(q)$ denote the kinetic and potential energies, respectively.
The Lagrangian dynamics of the system are governed by the Euler--Lagrange equation as
\begin{equation}
\frac{d}{dt} \left( \frac{\partial L}{\partial \dot{q}} \right) - \frac{\partial L}{\partial q} = 0.
\label{eq:euler_lagrange}
\end{equation}
By expanding the total derivative in \cref{eq:euler_lagrange} and solving for the acceleration $\ddot{q}$, the Lagrangian dynamics of the system can be represented as
\begin{equation}
\ddot{q} = \left( \frac{\partial^{2}L}{\partial\dot{q}^{2}} \right)^{-1} \left[\frac{\partial L}{\partial q}-\frac{\partial^{2}L}{\partial\dot{q}\partial q} \dot{q}\right].
\label{eq:lagrangian_acceleration}
\end{equation}

\noindent\textbf{Lagrangian graph neural network (L-GNN).} 
Suppose the above-mentioned system is represented by a graph $\mathcal{G}$, where each particle corresponds to a node in $\mathcal{G}$ and edges connect pairs of interacting nodes.
In this situation, an L-GNN parameterizes the kinetic and potential energies, $T(q,\dot{q})$ and $U(q)$, in \cref{eq:euler_lagrange0} through node-wise and edge-wise functions~\cite{bhattoo2022learning}, denoted as $T_{\theta}(q,\dot{q};\mathcal{G})$ and $U_{\phi}(q;\mathcal{G})$ with weight parameters $\theta$ and $\phi$, respectively.
Accordingly, the Lagrangian in \cref{eq:euler_lagrange0} is extended to incorporate the graph structure as
\begin{equation}
L(q,\dot{q};\mathcal{G})=T_{\theta}(q,\dot{q};\mathcal{G})-U_{\phi}(q;\mathcal{G}).
\label{eq:graph_lagrangian}
\end{equation}
Suppose the system is represented by multiple graphs $\mathcal{G}_1,\dots,\mathcal{G}_L$.
Then, \cref{eq:graph_lagrangian} can be extended as
\begin{equation}
L(q,\dot{q};\mathcal{G})= \sum_{l=1}^{L} \left( T_{\theta}(q,\dot{q};\mathcal{G}_l)-U_{\phi}(q;\mathcal{G}_l) \right).
\label{eq:graph_lagrangian2}
\end{equation}
Substituting Eq.~\eqref{eq:graph_lagrangian} or \cref{eq:graph_lagrangian2} into Eq.~\eqref{eq:lagrangian_acceleration} allows interactions encoded by the graph edges to be directly incorporated into the Lagrangian dynamics.
We use velocity-Verlet integration~\cite{swope1982computer} to numerically integrate the resulting acceleration over discrete time steps and update the particle coordinates and velocities.

\subsection{GraLagGS Overview}
\noindent\textbf{Task formulation.}
Let $\mathbf{I}^{\tau}_{n}$ denote an RGB image captured by the $n$-th camera at time $\tau$.
Given synchronized multi-view videos $\{\mathbf{I}^{\tau}_{n}\}_{n=1}^{N}$ captured by $N$ cameras over an observed time interval $\mathcal{T}_{\mathrm{obs}} := [0,\tau_{\max}]$, our goal is to reconstruct the dynamic scene and render it from arbitrary viewpoints at a target time. We consider both interpolation within $\mathcal{T}_{\mathrm{obs}}$ and extrapolation beyond it, $(\tau_{\max},3\tau_{\max}]$.\smallskip

\noindent\textbf{Brief Summary.}
The overall architecture of GraLagGS is illustrated in \cref{fig2}. Following LagrangeGS~\cite{sato2026lagrangegs}, we first obtain dense Gaussian particles and their trajectories from FreeGave~\cite{li2025freegave}.
Then, GraLagGS constructs a lightweight graph from control node, each associated with multiple particles (see \cref{sec:graph}).
After the construction, we train L-GNN and predict the control-node dynamics through time integration (see \cref{sec:optim}).
Finally, these trajectories are propagated to the original dense particles (see \cref{sec:skinning}).

\subsection{\label{sec:graph} Lightweight graph construction}
Given the dense Gaussian particles obtained from FreeGave~\cite{li2025freegave}, we first construct a naive graph, and then shrink it using our graph initialization and topology optimization.
This results in a lightweight graph for achieving Lagrangian dynamics of the particles within a practical time.\smallskip

\noindent\textbf{Graph initialization.} 
We first regard Gaussian particles as graph nodes and construct a naive graph $\mathcal{G}_{\rm nai}$ using Euclidean $k$-nearest-neighbor (kNN) connections (this paper uses $k = 20$), where an edge between a node pair is weighted by the Euclidean distance between the corresponding particles.
Subsequently, we select some control nodes among the nodes in $\mathcal{G}_{\rm nai}$ using farthest-point sampling (FPS).
These control nodes are used as seeds for network-Voronoi partitioning~\cite{erwig2000graph}, and we apply this partitioning to assign one Voronoi region for each node in $\mathcal{G}_{\rm nai}$. 
After the partitioning, we discard nodes and edges in $\mathcal{G}_{\rm nai}$ except the control nodes and then add an edge to each pair of control nodes if their Voronoi regions are adjacent.
We call this new graph ``initial graph" and denote it as $\mathcal{G}_{\rm{ini}}$.
If $\mathcal{G}_{\rm nai}$ contains multiple separated objects, the above process naturally produces multiple initial graphs, denoted as $\mathcal{G}_{\rm{ini}}^1,\mathcal{G}_{\rm{ini}}^2,\ldots,\mathcal{G}_{\rm{ini}}^K$ where $K$ is the number of objects.
These graphs are further refined by the topology optimization described below.\smallskip

\begin{figure}
\centering
\includegraphics[width=1.0\linewidth]{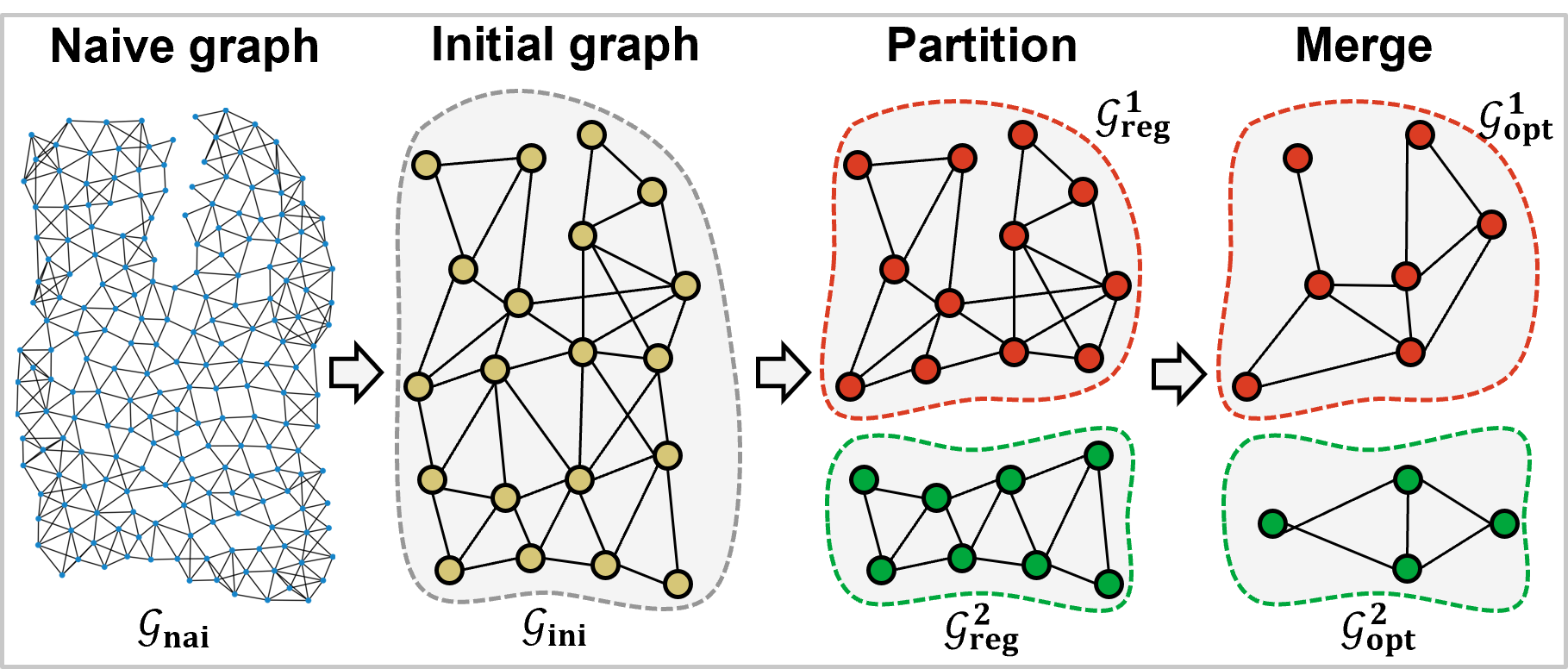}
\vspace{-6mm}
\caption{\label{fig:topo} \textbf{Lightweight graph construction.}
Given dense Gaussian particles, we first construct $\mathcal{G}_{\rm{nai}}$, and shrink it to initial graph $\mathcal{G}_{\rm{ini}}^k$ based on network-Voronoi partitioning. We further optimize the topology by separating kinematically separated objects for $\mathcal{G}_{\rm{reg}}^l$ and merge redundant nodes in highly rigid regions for $\mathcal{G}_{\rm{opt}}^l$.}
\vspace{-4mm}
\end{figure}

\noindent\textbf{Topology optimization.}
To separate spatially-adjacent but kinematically separated objects, we partition each initial graph $\mathcal{G}_{\rm{ini}}^k$ by evaluating its rigid-motion consistency with the control-node trajectories as depicted in \cref{fig:topo}. 
Let $q_i^\tau\in\mathbb{R}^3$ denote the position of the $i$-th control node at time $\tau$.
For the $k$-th initial graph $\mathcal{G}_{\rm ini}^k$, we evaluate its rigidity $e_{\rm rigid}(\mathcal{G}_{\rm ini}^k)$ that measures how well trajectories of all control nodes in $\mathcal{G}_{\rm ini}^k$ can be explained by a single rigid transformation:
{\small
\begin{equation}
e_{\rm rigid}(\mathcal{G}_{\rm ini}^k)=
\frac{1}{|\mathcal{T}_{\rm obs}||\mathcal{V}_{\rm ini}^k|}
\sum_{\tau\in\mathcal{T}_{\rm obs}}
\min_{\substack{R\in SO(3)\\P\in\mathbb{R}^3}}
\sum_{i\in\mathcal{V}_{\rm ini}^k}
\|R q_i^0 + P - q_i^\tau\|_2^2,
\label{eq:rigid_residual}
\end{equation}}%
\noindent
where $\mathcal{V}_{\rm ini}^k$ denotes the set of control nodes in $\mathcal{G}_{\rm ini}^k$.
A small $e_{\rm rigid}$ indicates that $\mathcal{G}_{\rm ini}^k$ moves approximately as a rigid body, whereas a large $e_{\rm rigid}$ suggests that it may contain multiple kinematically separated objects.
If $e_{\rm rigid}$ exceeds a threshold, we partition $\mathcal{G}_{\rm ini}^k$ into two graphs using 2-Means clustering on their spatial locations and trajectories, and remove graph edges crossing the resulting partition (these removed graphs are used in \cref{sec:optim}). This procedure is recursively applied until each graph exhibits a small $e_{\rm rigid}$ below the threshold. We denote the resulting graphs with rigid bodies as $\mathcal{G}_{\rm rig}^1,\ldots,\mathcal{G}_{\rm rig}^{L}$.

We further apply a stricter threshold on \cref{eq:rigid_residual} to each graph $\mathcal{G}_{\rm rig}^{l}\in\{ \mathcal{G}_{\rm rig}^1,\ldots,\mathcal{G}_{\rm rig}^{L} \}$ to identify highly rigid graphs. 
Within each graph, we sort the existing edges by their weights and merge the nodes connected by the shortest edges. 
The two endpoint nodes are replaced by a single merged node, whose position and velocity are obtained by averaging those of the original nodes. 
The connected edges of the original nodes are inherited by the merged node.
This process reduces redundant control nodes in rigid regions, yielding the optimized lightweight graphs $\mathcal{G}_{\rm opt}^1,\ldots,\mathcal{G}_{\rm opt}^{L}$. 

\begin{table*}
\centering
\caption{\label{tab:extrapolation} Short-term extrapolation performance on three dynamic-scene benchmarks. Best, second-best, and third-best results are highlighted in red, blue, and bold, respectively. GraLagGS consistently improves upon LagrangeGS across all datasets and metrics.}
\vspace{-3mm}
\resizebox{0.8\textwidth}{!}{
\begin{tabular}{r|ccc|ccc|ccc}
\toprule
&\multicolumn{3}{c|}{Dynamic Object Dataset}
&\multicolumn{3}{c|}{Dynamic Indoor Scene Dataset}
&\multicolumn{3}{c}{NVIDIA Dynamic Scene} \\
&PSNR$\uparrow$&SSIM$\uparrow$&LPIPS$\downarrow$
&PSNR$\uparrow$&SSIM$\uparrow$&LPIPS$\downarrow$
&PSNR$\uparrow$&SSIM$\uparrow$&LPIPS$\downarrow$ \\ \midrule
T-NeRF~\cite{pumarola2021d}         
&13.818&0.739&0.324&22.242&0.700&0.363&21.120&0.707&0.358\\
D-NeRF~\cite{pumarola2021d}         
&14.660&0.737&0.312&20.791&0.692&0.349&20.633&0.709&0.327\\
NSFF~\cite{li2021neural}            
&-     &-    &-    &24.163&0.795&0.289&-     &-    &-    \\
TiNeuVox~\cite{fang2022fast}        
&19.612&0.940&0.073&21.029&0.770&0.281&24.556&0.863&0.215\\
NVFi~\cite{li2023nvfi}              
&27.594&0.972&0.036&29.745&0.876&0.204&\bf{28.462}&0.876&0.214\\
DefGS~\cite{yang2024deformable}     
&19.849&0.949&0.045&21.380&0.819&0.188&24.240&0.895&0.140\\
TRACE~\cite{li2025trace}            
&\textcolor{blue}{31.597}&\textcolor{blue}{0.987}&\textcolor{blue}{0.009}&\bf{34.824}&\textcolor{blue}{0.965}&\bf{0.054}&\textcolor{blue}{29.341}&\textcolor{blue}{0.933}&\textcolor{blue}{0.074}\\ 
FreeGave~\cite{li2025freegave}      
&\red{31.987}&\red{0.990}&\red{0.007}&\textcolor{blue}{35.019}&\red{0.966}&\red{0.051}&27.250&0.918&\bf{0.086}\\
\midrule
LagrangeGS~\cite{sato2026lagrangegs}
&28.940&0.977&0.020&33.097&0.955&0.059&26.332&\bf{0.920}&0.087\\
GraLagGS                            
&\bf{29.593}&\bf{0.978}&\bf{0.016}&\red{35.544}&\bf{0.963}&\textcolor{blue}{0.052}&\red{29.392}&\red{0.934}&\red{0.071}\\
\bottomrule
\end{tabular}
}
\vspace{-3mm}
\end{table*}

\subsection{\label{sec:optim} L-GNN optimization and losses}
We optimize GraLagGS in two stages: the first stage learns the L-GNN dynamics by distilling the control-node trajectories obtained from FreeGave, while the second stage improves visual reconstruction quality through multi-view photometric supervision. The losses used in these two stages are described below. \smallskip

\noindent\textbf{Trajectory loss $\mathcal{L}_{\mathrm{traj}}$.}
To learn the L-GNN dynamics from the trajectory of FreeGave, we constrain the control-node trajectories $q_i^\tau$ predicted by GraLagGS with the corresponding FreeGave trajectories $\hat{q}_i^\tau$:
{\small
\begin{equation}
\mathcal{L}_{\mathrm{traj}}=
\frac{1}{M|\mathcal{T}_{\mathrm{obs}}|}
\sum_{\tau\in\mathcal{T}_{\mathrm{obs}}}
\sum_{i=1}^{M}
\left\|q_\tau^i-\hat{q}_\tau^i\right\|_2^2,
\label{eq:traj}
\end{equation}}%

\noindent\textbf{Rigid loss $\mathcal{L}_{\mathrm{rig}}$.}
To train GraLagGS with the as-rigid-as-possible (ARAP) prior, inspired from \cite{huang2024sc}, we regularize each optimized graph $\mathcal{G}_{\rm opt}^l$ with rigid loss $\mathcal{L}_{\mathrm{rig}}$:
{\small
\begin{equation}
\mathcal{L}_{\mathrm{rig}}=\frac{1}{L}
\sum_{l=1}^{L}
\frac{1}{|\mathcal{T}_{\mathrm{reg}}||\mathcal{V}_l|}
\sum_{\tau\in\mathcal{T}_{\mathrm{reg}}}
\min_{\substack{R\in SO(3)\\P\in\mathbb{R}^3}}
\sum_{i\in\mathcal{V}_l}
\left\|
R q_i^0+P-q_i^\tau
\right\|_2^2,
\label{eq:rigid_loss}
\end{equation}}%
where $\mathcal{V}_l$ denotes the set of control nodes in $\mathcal{G}_{\rm opt}^l$, and $\mathcal{T}_{\mathrm{reg}}$ denotes the rollout interval for structural regularization.\smallskip

\noindent\textbf{Holonomic loss $\mathcal{L}_{\mathrm{hol}}$.}
Although topology optimization in \cref{sec:graph} partitions non-rigid regions, some separated regions may exhibit semi-rigid motion with approximately preserved relative distances.
We therefore impose a holonomic constraint on the corresponding removed edges to prevent them from drifting apart.
Let $\mathcal{E}_{\rm{cut}}$ denote the set of edges removed during the graph partitioning of the topology optimization.
For each node pair $(i,j)\in\mathcal{E}_{\rm{cut}}$, we measure the temporal variation of its relative distance as
{\small
\begin{equation}
e_{\rm hol}(i,j)=
\frac{1}{|\mathcal{T}_{\rm obs}|}
\sum_{\tau\in\mathcal{T}_{\rm obs}}
\left(
d_{ij}^{\tau}-d_{ij}^{0}
\right)^2,
\end{equation}}%
where $d_{ij}^{\tau}=\|q_i^\tau-q_j^\tau\|_2$. 
For each edge $(i,j)$, we set $w_{ij}^{\rm hol}=1$ if $e_{\rm hol}(i,j)$ is under the given threshold as the holonomic edge and $w_{ij}^{\rm hol}=0$ otherwise. The holonomic loss $\mathcal{L}_{\mathrm{hol}}$ is described as
{\small
\begin{equation}
\mathcal{L}_{\mathrm{hol}}=
\frac{1}{|\mathcal{T}_{\mathrm{reg}}|}
\sum_{\tau\in\mathcal{T}_{\mathrm{reg}}}
\frac{\sum_{(i,j)\in\mathcal{E}_{\mathrm{cut}}}
w_{ij}^{\rm hol}\left(
d_{ij}^{\tau}-d_{ij}^{0}
\right)^2}{\sum_{(i,j)\in\mathcal{E}_{\mathrm{cut}}}
w_{ij}^{\rm hol}},
\label{eq:hol_loss}
\end{equation}}%

\noindent\textbf{Photometric loss $\mathcal{L}_{\mathrm{pho}}$.}
To improve the visual reconstruction quality, we supervise the rendered images using multi-view observations.
For arbitrary images $\mathbf{x}_1$ and $\mathbf{x}_2$, we first define the photometric residual as
{\small
\begin{equation}
\ell_{\mathrm{pho}}(\mathbf{x}_1,\mathbf{x}_2)
=(1-\lambda_{\mathrm{ssim}})
\|\mathbf{x}_1-\mathbf{x}_2\|_1
+\lambda_{\mathrm{ssim}}
\left(
1-\mathrm{SSIM}(\mathbf{x}_1,\mathbf{x}_2)
\right),
\label{eq:photo_term}
\end{equation}}%
where $\lambda_{\mathrm{ssim}}$ balances the $\ell_1$ and SSIM terms, and $\mathrm{SSIM}(\cdot,\cdot)$ denotes the Structural Similarity Index Measure (SSIM)~\cite{wang2004image}. We then compute the photometric loss $\mathcal{L}_{\mathrm{pho}}$ between each observed video frame $\mathbf{I}_n^\tau$ and its corresponding rendered image $\hat{\mathbf{I}}_n^\tau$ from GraLagGS:
{\small
\begin{equation}
\mathcal{L}_{\mathrm{pho}}
=\frac{1}{N|\mathcal{T}_{\mathrm{obs}}|}
\sum_{\tau\in\mathcal{T}_{\mathrm{obs}}}
\sum_{n=1}^{N}
\ell_{\mathrm{photo}}
(\hat{\mathbf{I}}^{\tau}_{n},\mathbf{I}^{\tau}_{n}).
\label{eq:photo}
\end{equation}}%

\noindent\textbf{Each stage objective.}
The first-stage objective is
\begin{equation}
\mathcal{L}_{\mathrm{stage1}}
=\mathcal{L}_{\mathrm{traj}}
+\lambda_{\mathrm{rig}}\mathcal{L}_{\mathrm{rig}}
+\lambda_{\mathrm{hol}}\mathcal{L}_{\mathrm{hol}}.
\label{eq:stage1}
\end{equation}
While $\mathcal{L}_{\mathrm{traj}}$ is evaluated only within the observed interval, $\mathcal{L}_{\mathrm{rig}}$ and $\mathcal{L}_{\mathrm{hol}}$ are also applied to extended rollouts to improve long-term stability. The weighting coefficients $\lambda_{\mathrm{rig}}$ and $\lambda_{\mathrm{hol}}$ control the contributions of the rigid and holonomic regularization, respectively.
The second-stage objective is described as
\begin{equation}
\mathcal{L}_{\mathrm{stage2}}
=\mathcal{L}_{\mathrm{pho}}
+\lambda_{\mathrm{rig}}\mathcal{L}_{\mathrm{rig}}
+\lambda_{\mathrm{hol}}\mathcal{L}_{\mathrm{hol}}.
\label{eq:stage2}
\end{equation}
During this stage, the scene representation is jointly refined under photometric supervision.\smallskip

\noindent\textbf{Model optimization.} 
For each optimized graph $\mathcal{G}_{\rm opt}^l$, the L-GNN computes the kinetic and potential energies according to \cref{eq:graph_lagrangian2}, yielding the corresponding Lagrangian.
The control-node accelerations are then derived from the Lagrangian and integrated using the velocity-Verlet integration~\cite{swope1982computer} to obtain the trajectories used in the losses above.

\begin{table}[t]
\centering
\caption{\label{tab:long_term_extent} Long-term geometric stability on the Fan scene measured by temporal changes in foreground extent. GraLagGS suppresses long-term degradation without post-hoc alignment of LagrangeGS.}
\vspace{-3mm}
\resizebox{\columnwidth}{!}{
\begin{tabular}{l|c|cccc}
\toprule
Method & Constraint & $0.0-0.5$ & $0.5-1.0$ & $1.0-1.5$ & $1.5-2.0$\\
\midrule
FreeGave~\cite{li2025freegave}       &-&1.92&1.46&6.41&9.40\\
LagrangeGS~\cite{sato2026lagrangegs} &$\checkmark$&1.95&1.25&2.63&1.40\\
GraLagGS                             &-&1.98&1.30&3.54&2.83\\
\bottomrule
\end{tabular}}
\vspace{-2mm}
\end{table}

\begin{figure*}
\centering
\includegraphics[width=1.\linewidth]{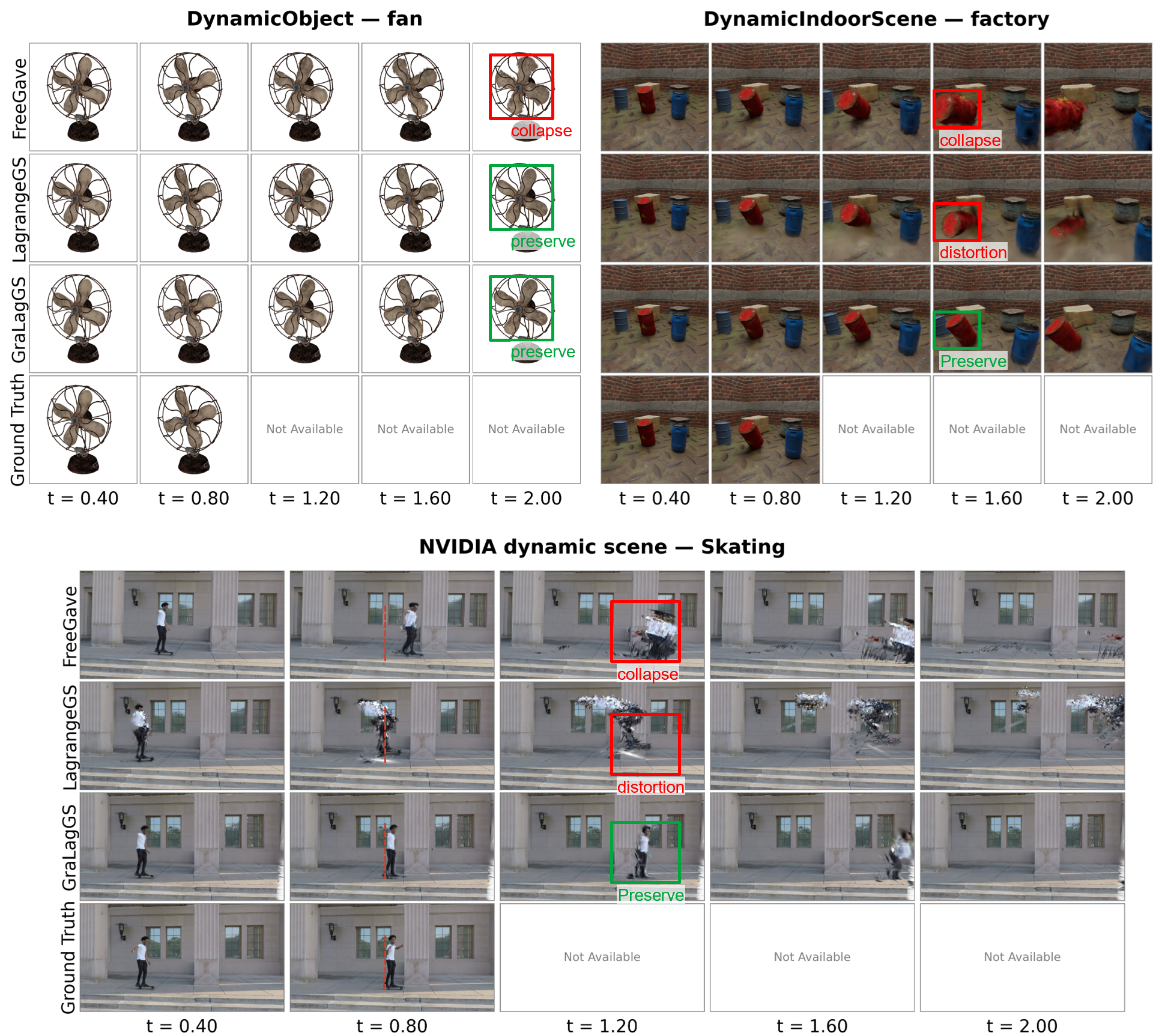}
\vspace{-6mm}
\caption{\label{fig:extrapolation1} Visual comparison of extrapolation on the Dynamic Object (Fan), Dynamic Indoor Scene (Factory), and NVIDIA Dynamic Scene (Skating) benchmarks. Ground-truth frames are available only within the observed interval. FreeGave progressively suffers from geometric collapse, while LagrangeGS alleviates collapse but still exhibits noticeable geometric distortion in challenging scenes. In contrast, GraLagGS better preserves the scene geometry over long rollouts by modeling interactions between neighboring control nodes directly within the learned Lagrangian dynamics. }
\vspace{-5mm}
\end{figure*}

\subsection{\label{sec:skinning} Particle motion propagation}
SC-GS~\cite{huang2024sc} represents the scene dynamics with the position, rotation, and scale of each control node, which are directly predicted by a deformation network and propagated to Gaussian particles through weighted blending.
However, the control-node rotation and scale mainly describe visual deformation and have limited physical meaning as independent dynamical states.
Therefore, GraLagGS models only the node position dynamics with the L-GNN and derives the rotation and scale from the predicted positions.
Specifically, we estimate the local deformation of each control node from the relative motion of its neighboring nodes and decompose it into rotation and scale using polar decomposition.
These derived quantities are then propagated to the Gaussian particles as following to \cite{huang2024sc}.


\section{Experiments}
We evaluate GraLagGS from both reconstruction and physics-based perspectives.
\cref{sec:4.1} describes the experimental setup, including datasets, baselines, and implementation details.
\cref{sec:4.2} evaluates reconstruction quality during short-term and long-term extrapolations.
\cref{sec:4.3} evaluates physics-based editing, including time reversal and counterfactual manipulation.
\cref{sec:4.4} analyzes the effect of the optimized graph both quantitatively and visualy.
Finally, \cref{sec:4.5,sec:4.6} present ablation studies and limitations, respectively.

\begin{figure*}
\centering
\includegraphics[width=\linewidth]{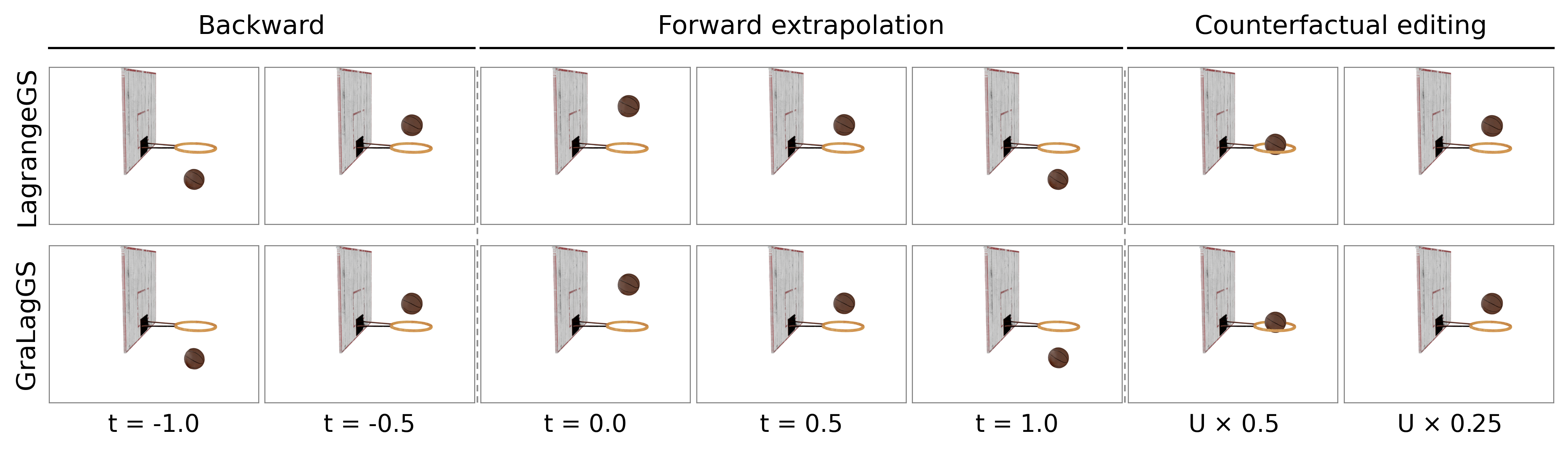}
\vspace{-8mm}
\caption{\label{fig:physics_editing}\textbf{Physics-based manipulation.} Comparison of LagrangeGS and GraLagGS under backward integration ($t=-1.0,-0.5$), forward rollout ($t=0.0,0.5,1.0$), and counterfactual editing by scaling the learned potential energy ($U\times0.5$ and $U\times0.25$). GraLagGS retains the backward-integration and counterfactual-editing capabilities of LagrangeGS.}
\vspace{-4mm}
\end{figure*}

\subsection{\label{sec:4.1}Experimental setup}
\noindent\textbf{Datasets.}
We evaluate GraLagGS on three benchmarks: Dynamic Object~\cite{li2023nvfi}, Dynamic Indoor Scene~\cite{li2023nvfi}, and NVIDIA Dynamic Scene~\cite{yoon2020novel}.
The Dynamic Object dataset contains six scenes exhibiting both rigid and deformable motions, while the Dynamic Indoor Scene dataset contains four scenes with multiple rigid objects moving against static backgrounds.
To further evaluate our method on real-world dynamic scenes, we use the NVIDIA Dynamic Scene dataset, which contains diverse dynamic motions captured by a synchronized multi-camera system.
For all datasets, we train on the observed temporal interval and evaluate future extrapolation beyond the training range.
\smallskip

\noindent\textbf{Baselines.} 
We compare GraLagGS with representative dynamic-scene reconstruction and extrapolation methods.
The deformation-based baselines include T-NeRF~\cite{pumarola2021d}, D-NeRF~\cite{pumarola2021d}, NSFF~\cite{li2021neural}, and DefGS~\cite{yang2024deformable}.
The physics-aware baselines include NVFi~\cite{li2023nvfi}, TRACE~\cite{li2025trace}, FreeGave~\cite{li2025freegave}, and LagrangeGS~\cite{sato2026lagrangegs}.
\smallskip

\noindent\textbf{Evaluation metrics.}
For short-term extrapolation with available ground-truth images, we evaluate rendering quality using Peak Signal-to-Noise Ratio (PSNR), Structural Similarity Index Measure (SSIM), and Learned Perceptual Image Patch Similarity (LPIPS).
For long-term extrapolation, where ground-truth images are unavailable, we assess geometric stability using temporal changes in the rendered foreground extent, which indicate progressive expansion or collapse of the reconstructed scene.
\smallskip

\noindent\textbf{Implementation details.}
GraLagGS uses trajectories estimated by FreeGave~\cite{li2025freegave} as supervision for control-node trajectory distillation.
All experiments are conducted on a single NVIDIA DGX Spark.
Detailed network architectures, optimization hyperparameters, graph-construction settings, and topology-optimization thresholds are provided in the supplementary material.

\subsection{\label{sec:4.2}Extrapolation}
We evaluate extrapolation quality by rolling out each method beyond the observed interval. \cref{tab:extrapolation} reports PSNR, SSIM, and LPIPS for short-term extrapolation. GraLagGS consistently outperforms LagrangeGS across all three benchmarks and all evaluation metrics. In particular, GraLagGS improves PSNR over LagrangeGS by $0.65$, $2.45$, and $3.06$ dB on each dataset, respectively. GraLagGS also achieves the best PSNR on Dynamic Indoor Scene and the best performance across all three metrics on NVIDIA Dynamic Scene. The NVIDIA Dynamic Scene dataset provides relatively sparse-view observations, the Lagrangian and graph-based constraints of GraLagGS provide effective regularization and enable state-of-the-art performance. 

For long-term extrapolation, ground-truth images are unavailable; we therefore evaluate geometric stability. As shown in \cref{tab:long_term_extent}, FreeGave exhibits rapidly increasing geometric distortion during extended rollout, whereas both Lagrangian approaches substantially suppress this degradation. LagrangeGS achieves the strongest geometric stability by imposing a global-rigid alignment, under which geometric preservation is explicitly enforced. In contrast, GraLagGS substantially suppresses long-term geometric degradation without imposing such a global rigidity constraint, demonstrating that stable scene structure can emerge from the learned graph-structured Lagrangian dynamics.

\cref{fig:extrapolation1} further illustrates the long-term extrapolation behavior across the three benchmarks. FreeGave progressively suffers from geometric collapse, while LagrangeGS suppresses collapse but still exhibits noticeable geometric distortion in challenging scenes. In contrast, GraLagGS preserves the geometry during long-term extrapolation by considering the particle relationships via its graph structure directly in the learned Lagrangian dynamics, without relying on post-hoc alignment.

\subsection{\label{sec:4.3}Physics-based editing}
Since GraLagGS, like LagrangeGS, explicitly models scene dynamics within a Lagrangian framework, it is expected to retain the same physics-based manipulation capabilities. We therefore evaluate time reversal and counterfactual physics editing.\smallskip

\noindent\textbf{Time reversal.}
Following LagrangeGS, we validate the time-reversal capability of GraLagGS by rolling out the learned L-GNN dynamics backward using a negative time step $-\Delta t$.
As shown in \cref{fig:physics_editing}, GraLagGS produces coherent past states while preserving the learned graph structure and interactions.\smallskip

\noindent\textbf{Counterfactual physics-based editing.}
Following LagrangeGS, we evaluate counterfactual physics-based editing by directly rescaling the learned potential energy $U$ at inference time.
As shown in \cref{fig:physics_editing}, changing the scaling factor alters the resulting motion without retraining, confirming that GraLagGS retains the editable physical dynamics of LagrangeGS while modeling interactions through the graph structure.

\begin{table}
\centering
\caption{\label{tab:graph_analysis} Quantitative comparison of graph representations. The control-node representation substantially reduces graph size and the memory required for BPTT rollout training, while topology optimization further removes redundant nodes and edges.}
\vspace{-3mm}
\resizebox{\columnwidth}{!}{
\begin{tabular}{l|cccc}
\toprule
Graph & \# Nodes & \# Edges & Parameter &Memory \\
\midrule
naive graph & 47640 & 198035 & 1110175 & $\sim  1$ TB\\
Initial graph        &   133 &    351 &   74039 & 1.88 GB\\
Optimized graph      &    31 &     46 &   71791 & 0.31 GB\\
\bottomrule
\end{tabular}}
\vspace{-3mm}
\end{table}

\begin{figure}
\centering
\includegraphics[width=\linewidth]{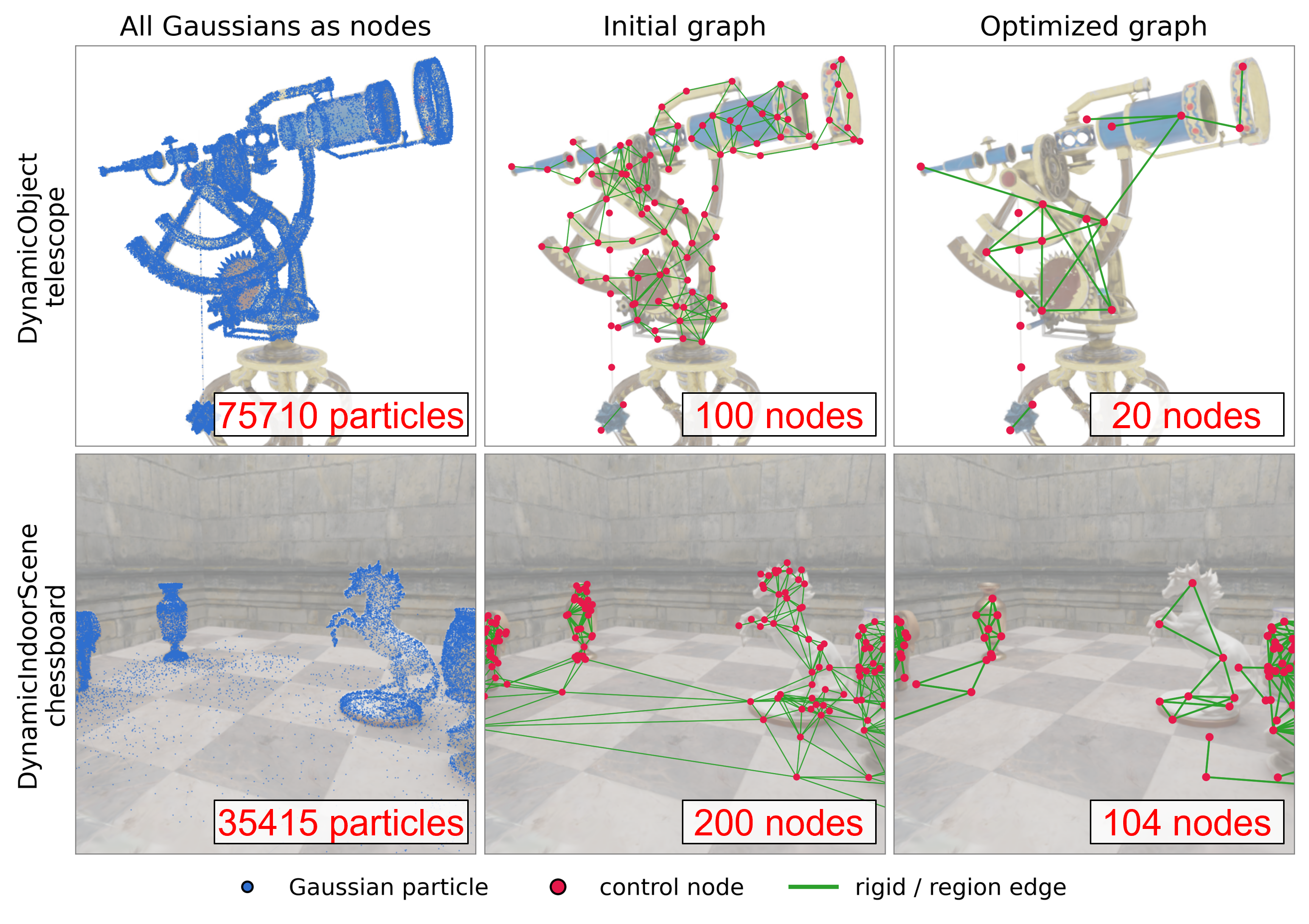}
\vspace{-6mm}
\caption{\label{fig:graph_analysis} Comparison of graph representations on the Dynamic Object (Telescope) and Dynamic Indoor Scene (Chessboard) scenes. A naive graph requires tens of thousands of Gaussian particles as nodes, whereas the initial graph reduces the representation to approximately $10^2$ nodes. Our topology optimization further removes redundant nodes, yielding a substantially lightweight graph for L-GNN.}
\vspace{-4mm}
\end{figure}

\subsection{\label{sec:4.4}Analysis of graph construction}
We compare three graph representations: (i) a naive graph that treats each Gaussian particle as a node, (ii) the control-node graph constructed using graph initialization, and (iii) the optimized graph after topology optimization. As shown in \cref{tab:graph_analysis}, the naive graph contains $47{,}640$ nodes and $198{,}035$ edges and requires approximately $1$~TB of memory for back propagation through time (BPTT) rollout during training, making direct particle-wise L-GNN modeling impractical. The initial graph representation reduces the graph to $133$ nodes and $351$ edges, lowering the BPTT memory requirement to $1.88$~GB. Topology optimization further reduces the graph to $31$ nodes and $46$ edges, requiring only $0.31$~GB. \cref{fig:graph_analysis} qualitatively shows that redundant nodes are aggressively removed from coherently moving regions.

\subsection{\label{sec:4.5}Ablation Study}
We evaluate the three main components of GraLagGS in \cref{tab:ablation}: graph initialization (\cref{sec:graph}), interaction modeling in the L-GNN potential (\cref{sec:prelim}), and topology optimization (\cref{sec:graph}). For \textit{w/o graph init.}, we replace our graph initialization with a conventional Euclidean distance-based graph initialization. For \textit{w/o interaction potential}, we remove the interaction potential in L-GNN, preventing neighboring control nodes from directly influencing each other through the learned Lagrangian dynamics. For \textit{w/o topology optim.}, we keep the initial graph topology without our topology optimization. Replacing the our graph initialization causes the largest performance degradation, indicating that avoiding spurious edges between spatially-adjacent but separated objects is critical for accurate dynamics. Removing the interaction potential also degrades all metrics, confirming the importance of explicitly modeling interactions between neighboring control nodes within the Lagrangian dynamics. Our topology optimization produces a smaller but consistent improvement in extrapolation quality, as well as the memory efficiency in~\cref{tab:graph_analysis}. The full GraLagGS achieves the best overall performance.

\begin{table}[t]
\centering
\caption{\label{tab:ablation} Ablation study of the main components of GraLagGS. We evaluate the effects of our graph initialization, interaction modeling in the L-GNN potential, and our topology optimization.}
\vspace{-3mm}
\resizebox{0.8\columnwidth}{!}{
\begin{tabular}{l|ccc}
\toprule
Method & PSNR$\uparrow$ & SSIM$\uparrow$ & LPIPS$\downarrow$ \\
\midrule
w/o graph init.   &22.164&0.958&0.041\\
w/o interaction potential &28.325&0.958&0.019\\
w/o topology optim. &29.460&0.975&0.016\\ \midrule
GraLagGS            &29.593&0.978&0.016\\
\bottomrule
\end{tabular}}
\vspace{-3mm}
\end{table}

\subsection{\label{sec:4.6}Limitations}
GraLagGS currently relies on control-node trajectories derived from a pre-trained FreeGave, making the learned dynamics dependent on the quality of its estimated geometry and dynamics. Reducing this dependence, for example by jointly learning the 3DGS and its physical dynamics without relying on pre-computed trajectories, is an important direction for future work. In addition, the optimized graph is computed from videos within the observed-time range and fixed during extrapolation. Extending GraLagGS to dynamically update its graph during extrapolation would enable modeling of previously unseen contacts, collisions, and topology changes, providing a more flexible representation of physical interactions.
\section{Conclusion}
We presented GraLagGS that exploits a L-GNN to model Lagrangian dynamics while naturally considering the particle relationships. For computational tractability, we construct a lightweight graph through our graph initialization and topology optimization.
Experiments demonstrate that GraLagGS improves reconstruction quality during extrapolation on three dynamics-scene benchmarks, while also supporting time reversal and counterfactual physics-based editing.

{
    \small
    \bibliographystyle{ieeenat_fullname}
    \bibliography{main}
}
\clearpage
\maketitlesupplementary
\appendix

\renewcommand{\thefigure}{\Alph{figure}}
\renewcommand{\thetable}{\Alph{table}}
\setcounter{figure}{0}
\setcounter{table}{0}


\begin{center}
    {\bfseries Contents}
\end{center}
\begin{itemize}
    \item[\textbf{A.}]{Additional Implementation Details} \dotfill \pageref{sec:supp_impl}
    \item[\textbf{B.}]{Additional Results} \dotfill \pageref{sec:supp_add_result}
\end{itemize}

\section{\label{sec:supp_impl} Additional Implementation Details}
\subsection{\label{sec:supp_lgnn} L-GNN Architecture}

\noindent\textbf{Overview.}
As described in the main paper, GraLagGS models the Lagrangian dynamics using an L-GNN~\cite{bhattoo2022learning}.
The L-GNN consists of two GNNs, referred to as the potential-energy GNN (PE-GNN) and kinetic-energy GNN (KE-GNN), which predict the potential and kinetic energies, respectively.
We compute the Lagrangian from these energies as \cref{eq:graph_lagrangian2}.
Both networks share the same basic architecture but process different state variables corresponding to the potential and kinetic terms.\smallskip

\noindent\textbf{Input features and pre-processing.}
For a control node $i$, the L-GNN receives its position $q_i$ and velocity $\dot{q}_i$.
For an edge $(i,j)$, we define the relative position $\Delta q_{ij}$ and velocity $\Delta\dot{q}_{ij}$ as
\begin{equation}
\Delta q_{ij}=q_i-q_j,\qquad \Delta\dot{q}_{ij}=\dot{q}_i-\dot{q}_j.
\end{equation}
We further define the velocity-related edge feature $\omega_{ij}$ as
\begin{equation}
\omega_{ij}=\Delta q_{ij}\times\Delta\dot{q}_{ij}.
\end{equation}
The node and edge features are independently mapped to latent representations using MLPs $f_{\mathrm{node}}$ and $f_{\mathrm{edge}}$, respectively. For the PE-GNN, the initial node and edge embeddings are given by
\begin{equation}
\mathbf{h}_{i}^{0}=\sigma\!\left(f_{\mathrm{node}}(q_i)\right),\qquad \mathbf{h}_{ij}^{0}=\sigma\!\left(f_{\mathrm{edge}}(\Delta q_{ij})\right),
\end{equation}
where $\mathbf{h}_{i}^{0}$ and $\mathbf{h}_{ij}^{0}$ denote the initial latent representations of node $i$ and edge $(i,j)$, respectively. The KE-GNN instead uses $\dot{q}_i$ and $\omega_{ij}$ as the corresponding node and edge inputs. Here, $\sigma(\cdot)$ denotes the SquarePlus activation function.\smallskip

\noindent\textbf{Message passing.}
The latent node and edge representations are iteratively updated through message passing over the graph. Let $\mathbf{h}_{i}^{l}$ and $\mathbf{h}_{ij}^{l}$ denote the latent representations of node $i$ and edge $(i,j)$ at the $l$-th message-passing layer, respectively. The edge representation is first updated using the representations of its two endpoint nodes:
\begin{equation}
\mathbf{h}_{ij}^{l+1}=\sigma\!\left(f_{\mathcal{E}}^{l}\!\left(\mathbf{h}_{ij}^{l}+\mathbf{W}_{\mathcal{E}}^{l}[\mathbf{h}_{i}^{l}\Vert\mathbf{h}_{j}^{l}]\right)\right),
\end{equation}
where $f_{\mathcal{E}}^{l}$ denotes the edge-update MLP, $\mathbf{W}_{\mathcal{E}}^{l}$ is a learnable linear transformation, and $\Vert$ denotes concatenation. The node representation is then updated by aggregating information from its incident edges:
\begin{equation}
\mathbf{h}_{i}^{l+1}=\sigma\!\left(f_{\mathcal{V}}^{l}\!\left(\mathbf{h}_{i}^{l}+\sum_{j\in\mathcal{N}_{i}}\mathbf{W}_{\mathcal{V}}^{l}\mathbf{h}_{ij}^{l}\right)\right),
\end{equation}
where $\mathcal{N}_{i}$ denotes the set of neighboring nodes connected to node $i$, $f_{\mathcal{V}}^{l}$ denotes the node-update MLP, and $\mathbf{W}_{\mathcal{V}}^{l}$ is a learnable linear transformation. This message-passing operation allows the predicted energy to depend on the states of neighboring nodes through the graph topology.\smallskip

\noindent\textbf{Potential and kinetic energy prediction.}
After message passing, the resulting latent representations are mapped to scalar energy contributions and aggregated over each graph.
The PE-GNN and KE-GNN therefore output the graph-wise potential energy $U_{\phi}$ and kinetic energy $T_{\theta}$, respectively, which are used to compute the Lagrangian in \cref{eq:graph_lagrangian2} and node acceleration in \cref{eq:lagrangian_acceleration}.\smallskip

\noindent\textbf{Network configuration.}
We follow the architecture and publicly available implementation\footnote{\url{https://github.com/M3RG-IITD/rigid_body_dynamics_graph}} of L-GNN~\cite{bhattoo2022learning}.
The node and edge features are projected to 5-dimensional latent representations, and each message-passing MLP contains one hidden layer with 10 units.
SquarePlus is used for the nonlinear activation functions.

\subsection{\label{sec:supp_graph} Lightweight Graph Construction}
In this subsection, we first briefly revisit the lightweight graph construction described in the main paper, and then provide the implementation details and parameter settings that were omitted due to the space limitation.
We organize the description according to the two main processes, graph initialization and topology optimization.

\noindent\textbf{Overview.}
We first prepare the dense Gaussian particles obtained from FreeGave~\cite{li2025freegave}.
We regard these particles as graph nodes and construct a naive graph $G_{\mathrm{nai}}$ by connecting each node to its Euclidean $k$-nearest neighbors with edges.
We then sample control nodes from $G_{\mathrm{nai}}$ and construct an initial graph $G_{\mathrm{ini}}$ by introducing edges between control nodes based on network-Voronoi partitioning.
To separate spatially adjacent but kinematically distinct objects, we partition each $G_{\mathrm{ini}}$ according to the rigid-motion consistency of the observed control-node trajectories.
Finally, we merge redundant control nodes in highly rigid regions to obtain the optimized graph $G_{\mathrm{opt}}$.
The overall procedure is illustrated in \cref{fig:topo}.\smallskip

\noindent\textbf{Graph initialization.}
For graph initialization, FPS is applied to the dynamic Gaussian particles at the canonical time $t=0$ to select the control nodes.
The number of control nodes is set to either 100 or 200 depending on the scene, as summarized in \cref{tab:graph_param}.
For network-Voronoi partitioning, we compute the shortest-path distance from all control nodes to the Gaussian particles using multi-source Dijkstra on the weighted graph, where each edge is weighted by the Euclidean distance between its endpoint particles.
Each Gaussian particle is assigned to the control node with the shortest graph distance.
An edge is then introduced between two control nodes if at least one edge of the dense graph crosses their corresponding Voronoi regions.

\noindent\textbf{Topology optimization.}
Topology optimization is performed using the node trajectories from FreeGave.
For graph partitioning, the rigidity threshold is automatically determined from the trajectory noise level as
\begin{equation}
\tau_{\mathrm{rig}}=\mathrm{clamp}(5\epsilon,\,0.005,\,0.4),
\end{equation}
where $\epsilon$ denotes the trajectory noise estimated from local Kabsch residuals.
For 2-Means clustering, we concatenate the normalized canonical positions and temporal displacements of the control nodes, with the trajectory feature weighted by 2.0.
Topology refinement is performed every 300 iterations between iterations 1500 and 4000.
For node merging, only regions whose rigidity error is below $0.9\tau_{\mathrm{rig}}$ are considered highly rigid.
Within each such region, short edges are successively contracted while respecting the minimum node count and reduction ratio specified in \cref{tab:graph_param}.
Edges removed during graph partitioning are retained for holonomic regularization when their relative edge-length variation is below the corresponding threshold $\tau_{\mathrm{hol}}$.
The scene-dependent parameters used for graph initialization and topology optimization are summarized in \cref{tab:graph_param}.

\begin{table}[t]
\centering
\caption{Scene-dependent parameters for lightweight graph construction.}
\label{tab:graph_param}
\resizebox{1.0\columnwidth}{!}{
\begin{tabular}{lcccc}
\toprule
Scene & Initial nodes & Max. regions & Merge ratio & $\tau_{\mathrm{hol}}$ \\
\midrule
Telescope & 100 & 20 & 0.5 & 0.01 \\
Bat       & 100 & 20 & 0.5 & 0.01 \\
Whale     & 100 & 20 & 0.5 & 0.01 \\
Shark     & 100 & 20 & 0.5 & 0.01 \\
Fan       & 200 & 30 & 0.3 & 0.15 \\
Falling Ball & 200 & 30 & 0.3 & 0.15 \\
Indoor scenes & 200 & 30 & 0.3 & 0.15 \\
NVIDIA scenes & 200 & 30 & 0.3 & 0.15 \\
\bottomrule
\end{tabular}}
\end{table}

\subsection{\label{sec:supp_optimization} Training and Optimization}

As described in the main paper, GraLagGS is optimized in two stages.
Stage 1 performs trajectory distillation for 5,000 iterations, followed by Stage 2 photometric fine-tuning for 20,000 iterations.
We use Adam for optimization.
The learning rate of the L-GNN parameters is initialized to $8.0\times10^{-4}$ and decayed to $1.6\times10^{-6}$ using a delayed exponential schedule.
Gradient clipping with a maximum norm of 1.0 is applied throughout training.
The loss weights are set to $\lambda_{\mathrm{rig}}=2.0$ and $\lambda_{\mathrm{hol}}=1.0$ in Stage 1, and $\lambda_{\mathrm{rig}}=0.2$ and $\lambda_{\mathrm{hol}}=0.1$ in Stage 2.
For the photometric loss, we set $\lambda_{\mathrm{ssim}}=0.2$.
The rigid and holonomic regularizations are disabled during the first 1,000 iterations and linearly increased to their target weights over the subsequent 1,500 iterations.
The integration step $\Delta t$ is set to the temporal interval between consecutive teacher frames.
For the extended rollout used for structural regularization, we set the upper bound of $T_{\mathrm{reg}}$ to $2.0$.
In Stage 1, only the L-GNN and node-related parameters are optimized while the Gaussian representation is fixed.
In Stage 2, the L-GNN continues to be optimized together with the Gaussian position, appearance, opacity, scale, and rotation parameters.
Gaussian densification is disabled during this stage.

\begin{table*}[t]
\centering
\caption{\label{tab:perscene-dyn} Per-scene short-term extrapolation results on the Dynamic Object dataset, Dynamic Indoor Scene dataset.}
\resizebox{2.\columnwidth}{!}{
\begin{tabular}{r|ccc|ccc|ccc|ccc}
\toprule
&\multicolumn{3}{c|}{Dynamic Object (Fan)}&\multicolumn{3}{c|}{Dynamic Object (Telescope)}&\multicolumn{3}{c|}{Dynamic Object (Falling-ball)}&\multicolumn{3}{c}{Dynamic Object (Bat)} \\
&PSNR$\uparrow$&SSIM$\uparrow$&LPIPS$\downarrow$&PSNR$\uparrow$&SSIM$\uparrow$&LPIPS$\downarrow$ 
&PSNR$\uparrow$&SSIM$\uparrow$&LPIPS$\downarrow$&PSNR$\uparrow$&SSIM$\uparrow$&LPIPS$\downarrow$ \\ 
\midrule
FreeGave  &32.393&0.986&0.009&40.401&0.998&0.002&38.321&0.997&0.003&27.235&0.982&0.013\\
LagrangeGS&33.908&0.984&0.014&29.939&0.977&0.009&40.862&0.996&0.005&21.956&0.969&0.037\\
GraLagGS  &29.939&0.978&0.016&28.086&0.968&0.014&40.437&0.995&0.005&24.376&0.974&0.027\\
\bottomrule
\toprule
&\multicolumn{3}{c|}{Dynamic Object (Shark)}&\multicolumn{3}{c|}{Dynamic Object (Whale)}
&\multicolumn{3}{c|}{NVIDIA Dynamic Scene (Skating)}&\multicolumn{3}{c}{NVIDIA Dynamic Scene (Truck)} \\
&PSNR$\uparrow$&SSIM$\uparrow$&LPIPS$\downarrow$&PSNR$\uparrow$&SSIM$\uparrow$&LPIPS$\downarrow$ 
&PSNR$\uparrow$&SSIM$\uparrow$&LPIPS$\downarrow$&PSNR$\uparrow$&SSIM$\uparrow$&LPIPS$\downarrow$ \\ 
\midrule
FreeGave  &29.236&0.990&0.005&28.950&0.989&0.009&26.486&0.920&0.095&28.015&0.915&0.076\\
LagrangeGS&21.991&0.963&0.031&24.983&0.974&0.022&25.705&0.933&0.089&26.958&0.907&0.086\\
GraLagGS  &27.037&0.977&0.018&27.683&0.978&0.017&29.428&0.943&0.073&29.356&0.925&0.070\\
\bottomrule
\toprule
&\multicolumn{3}{c|}{Dynamic Indoor (Dark room)}&\multicolumn{3}{c|}{Dynamic Indoor (Chessboard)}
&\multicolumn{3}{c|}{Dynamic Indoor (Factory)}&\multicolumn{3}{c}{Dynamic Indoor (Dining)}\\
&PSNR$\uparrow$&SSIM$\uparrow$&LPIPS$\downarrow$&PSNR$\uparrow$&SSIM$\uparrow$&LPIPS$\downarrow$ 
&PSNR$\uparrow$&SSIM$\uparrow$&LPIPS$\downarrow$&PSNR$\uparrow$&SSIM$\uparrow$&LPIPS$\downarrow$ \\ 
\midrule
FreeGave  &36.458&0.963&0.062&35.016&0.970&0.044&35.765&0.966&0.048&32.838&0.963&0.048\\
LagrangeGS&35.409&0.958&0.067&32.935&0.939&0.052&34.067&0.958&0.054&29.976&0.947&0.064\\
GraLagGS  &36.805&0.960&0.065&35.861&0.973&0.041&34.711&0.958&0.051&34.798&0.960&0.051\\
\bottomrule
\end{tabular}
}
\end{table*}

\begin{figure*}
\centering
\includegraphics[width=\linewidth]{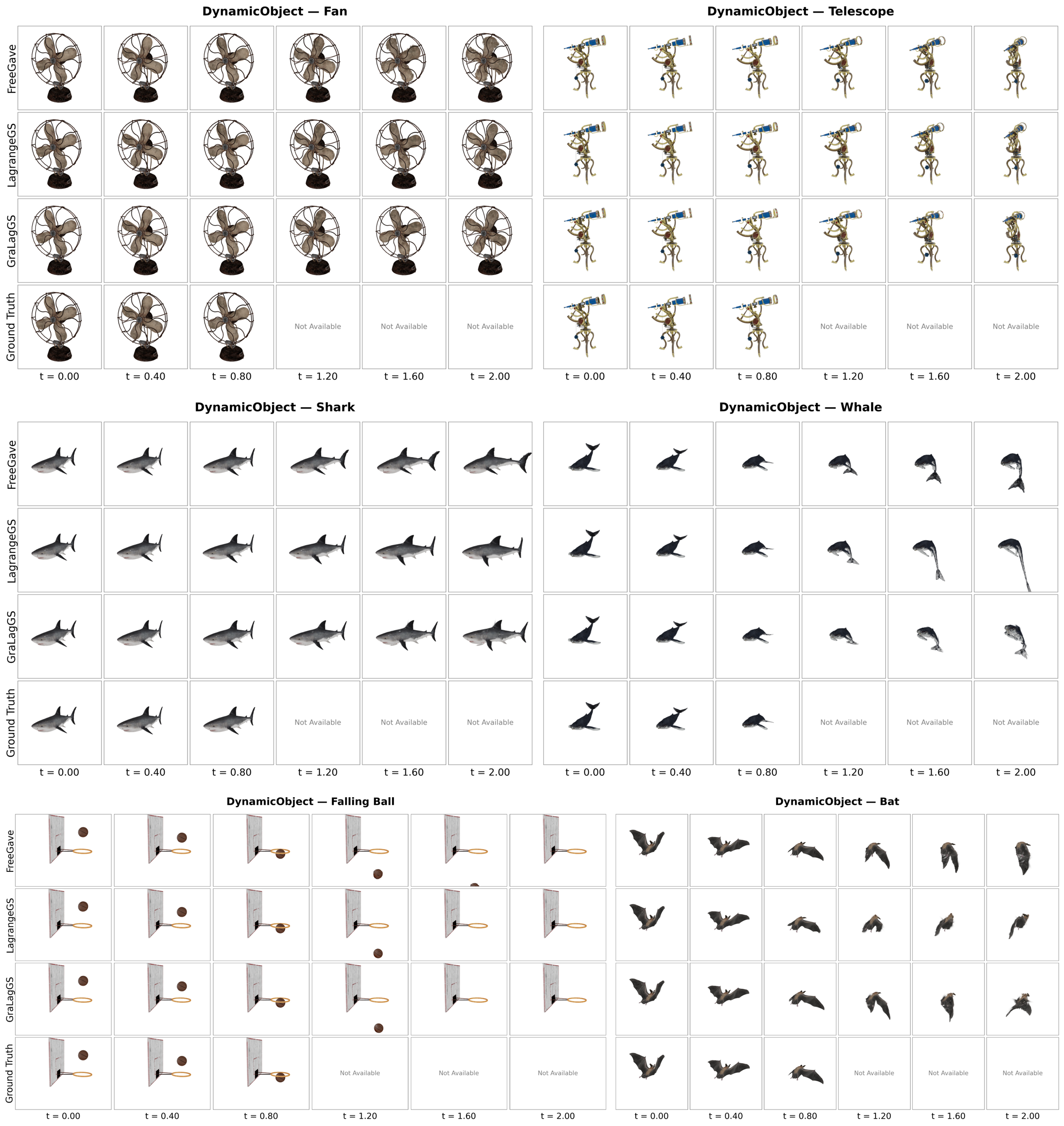}
\vspace{-7mm}
\caption{\label{fig:sup1} Additional extrapolation results on Dynamic Object scenes.}
\vspace{-4mm}
\end{figure*}

\begin{figure*}
\centering
\includegraphics[width=\linewidth]{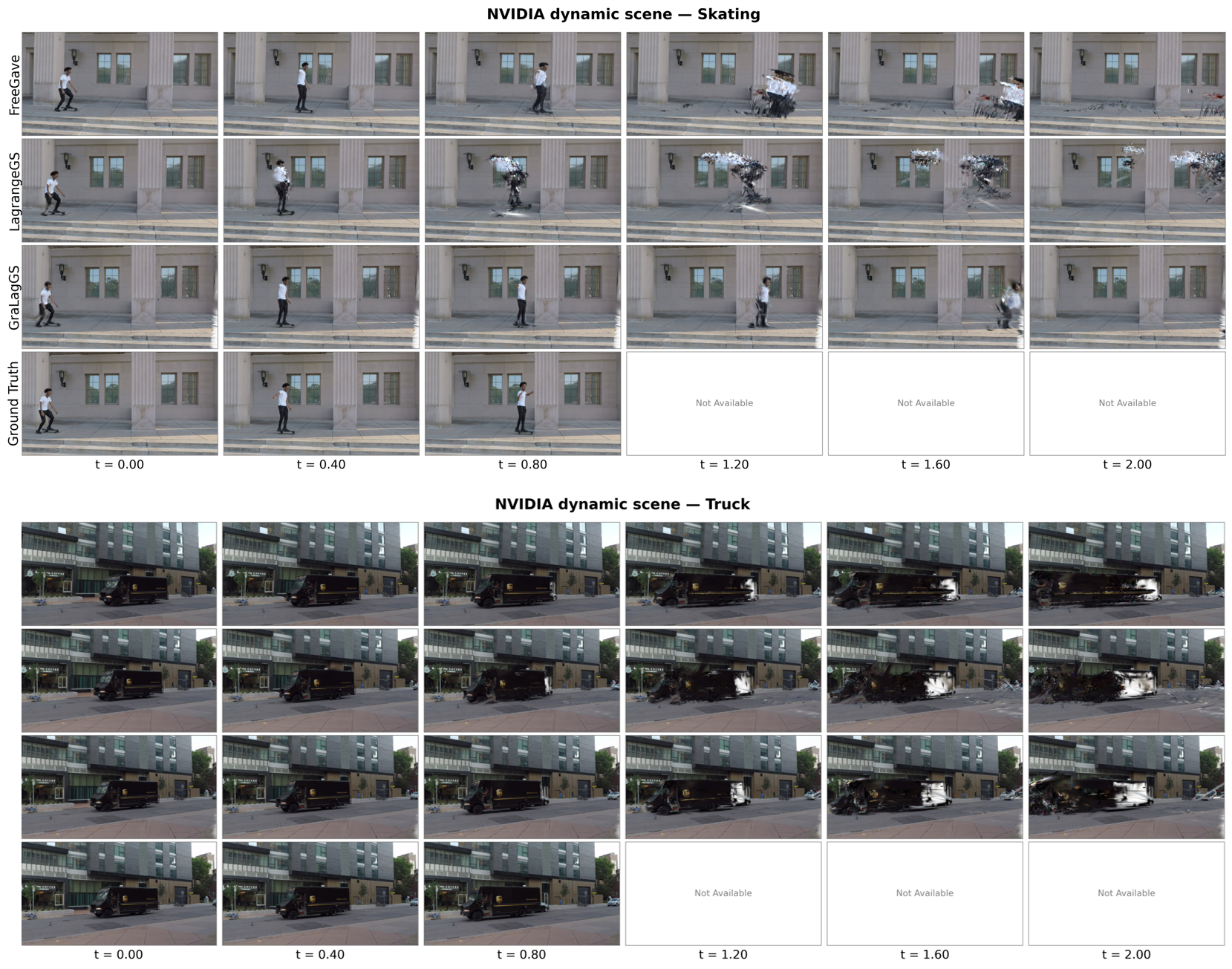}
\vspace{-7mm}
\caption{\label{fig:sup2} Additional extrapolation results on NVIDIA Dynamic scenes.}
\vspace{-4mm}
\end{figure*}

\begin{figure*}
\centering
\includegraphics[width=\linewidth]{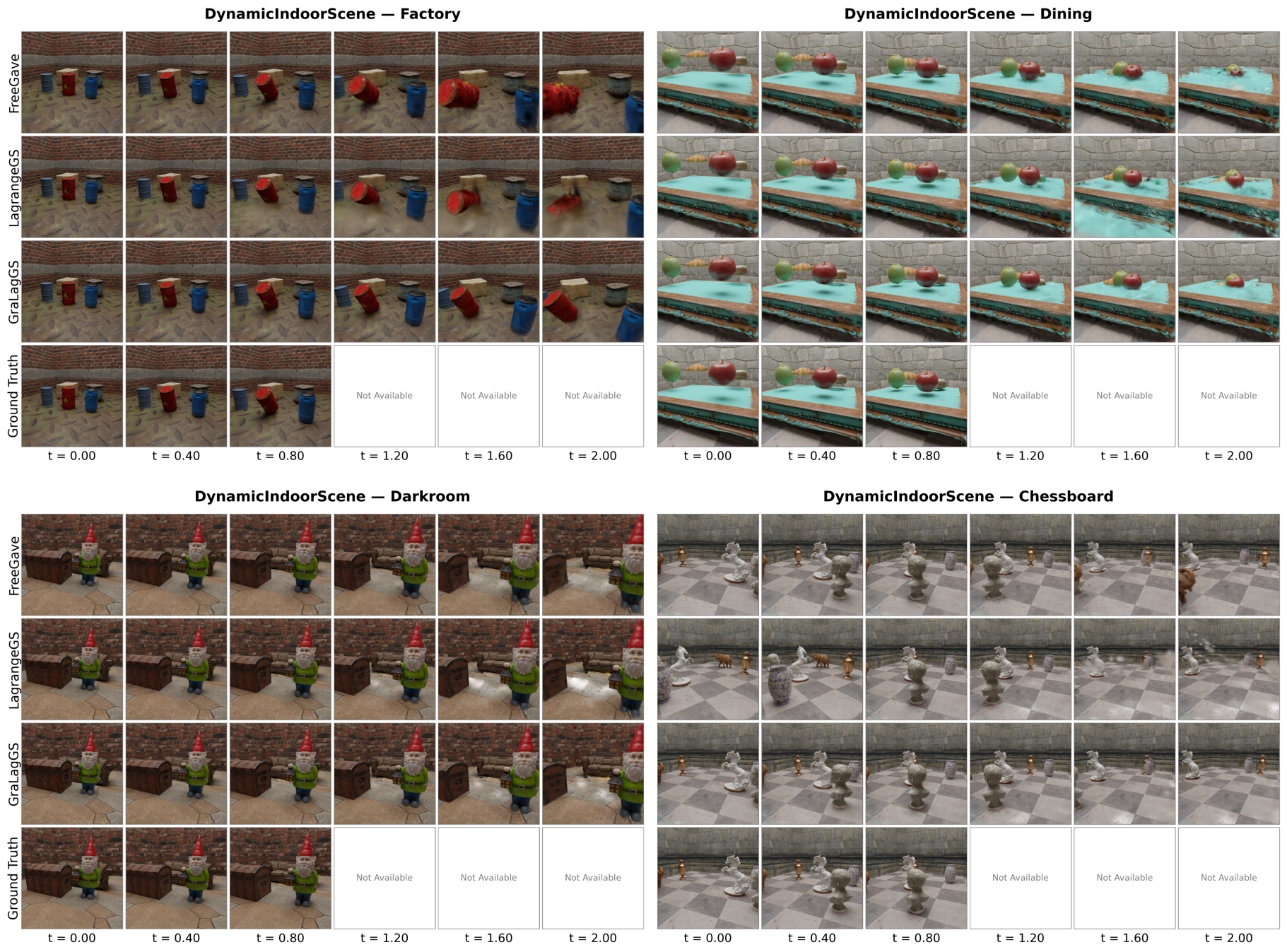}
\vspace{-7mm}
\caption{\label{fig:sup3} Additional extrapolation results on Dynamic Indoor scenes.}
\vspace{-4mm}
\end{figure*}

\subsection{\label{sec:supp_propagation} Particle Motion Propagation}

As described in the main paper, GraLagGS predicts only the positions of the control nodes using the L-GNN, while their rotations and scales are derived from the predicted node positions.
Here, we describe the local-deformation estimation and polar decomposition used for this propagation.

For each control node $i$, we estimate a local deformation gradient $\mathbf{F}_{i}^{\tau}\in\mathbb{R}^{3\times3}$ from the relative positions of its neighboring nodes.
Let $\mathcal{N}_i$ denote the neighboring control nodes of node $i$ in the optimized graph, and let $\mathbf{q}_{i}^{0}$ and $\mathbf{q}_{i}^{\tau}$ denote its canonical and predicted positions, respectively.
The deformation gradient is obtained by minimizing
\begin{equation}
\mathbf{F}_{i}^{\tau}=\arg\min_{\mathbf{F}}\sum_{j\in\mathcal{N}_{i}}\left\|(\mathbf{q}_{j}^{\tau}-\mathbf{q}_{i}^{\tau})-\mathbf{F}(\mathbf{q}_{j}^{0}-\mathbf{q}_{i}^{0})\right\|_{2}^{2},
\end{equation}
We then apply polar decomposition to the estimated local deformation gradient:
\begin{equation}
\mathbf{F}_{i}^{\tau}=\mathbf{R}_{i}^{\tau}\mathbf{S}_{i}^{\tau},
\end{equation}
where $\mathbf{R}_{i}^{\tau}\in SO(3)$ represents the local rotation and $\mathbf{S}_{i}^{\tau}$ is a symmetric positive-semidefinite matrix representing the local stretch.
In practice, we compute the decomposition through the singular value decomposition $\mathbf{F}_{i}^{\tau}=\mathbf{U}_{i}^{\tau}\mathbf{\Sigma}_{i}^{\tau}(\mathbf{V}_{i}^{\tau})^{\top}$ and obtain
\begin{equation}
\mathbf{R}_{i}^{\tau}=\mathbf{U}_{i}^{\tau}(\mathbf{V}_{i}^{\tau})^{\top},\qquad
\mathbf{S}_{i}^{\tau}=\mathbf{V}_{i}^{\tau}\mathbf{\Sigma}_{i}^{\tau}(\mathbf{V}_{i}^{\tau})^{\top}.
\end{equation}
The resulting translation, rotation, and local stretch of the control nodes are then propagated to the dense Gaussian particles through the weighted blending used in SC-GS~\cite{huang2024sc}.
Accordingly, GraLagGS updates the Gaussian positions using the predicted control-node trajectories, while their rotations and scales are updated from the locally estimated deformation without introducing additional dynamical variables.

\section{\label{sec:supp_add_result} Additional Results}

\noindent\textbf{Detailed quantitative results.}
We provide per-scene short-term extrapolation results corresponding to the dataset-level results reported in the main paper.
\cref{tab:perscene-dyn} reports PSNR, SSIM, and LPIPS for the six Dynamic Object scenes, four Dynamic Indoor Scene scenes, and two NVIDIA dynamic scenes.
The per-scene results provide a more detailed comparison between FreeGave, LagrangeGS, and GraLagGS, and confirm the overall trend reported in the main paper.\smallskip

\noindent\textbf{Additional visual results.}
\cref{fig:sup1,fig:sup2,fig:sup3} provide additional extrapolation results on all evaluated scenes.
GraLagGS generally preserves scene geometry more consistently during long-term extrapolation, particularly in challenging scenes such as NVIDIA dynamic scene dataset.

\end{document}